\documentclass[lettersize,journal]{IEEEtran}
\usepackage{amsmath,amsfonts,amssymb}
\usepackage{algorithmic}
\usepackage{algorithm}
\usepackage{array}
\usepackage[caption=false,font=normalsize,labelfont=sf,textfont=sf]{subfig}
\usepackage{textcomp}
\usepackage{stfloats}
\usepackage{url}
\usepackage{verbatim}
\usepackage{graphicx}
\usepackage{cite}
\usepackage{booktabs}
\usepackage{multirow}
\usepackage{xcolor}
\usepackage{colortbl}
\usepackage{microtype}
\usepackage{hyperref}

\definecolor{lightpurple}{RGB}{235, 235, 250}

\begin{document}

\title{AeroVLA+: A Minimalist End-to-End Vision-Language-Action Framework for UAV Navigation with Onboard Deployment}

\author{Peng Xu, Chengcheng Wang, Linbo Wang, Xiaoheng Deng, and Shaohua Wan%
\thanks{Corresponding author: Shaohua Wan.}%
\thanks{Peng Xu, Chengcheng Wang, and Shaohua Wan are with the University of Electronic Science and Technology of China, Chengdu, China, and also with the Shenzhen Institute for Advanced Study, UESTC, Shenzhen, China (e-mail: xupeng23@std.uestc.edu.cn; wcc@std.uestc.edu.cn; shaohua.wan@uestc.edu.cn).}%
\thanks{Linbo Wang is with the School of Computer Science and Technology, Anhui University, Hefei 230601, China (e-mail: wanglb@ahu.edu.cn).}%
\thanks{Xiaoheng Deng is with the School of Electronic Information, Central South University, Changsha 410075, China (e-mail: dxh@csu.edu.cn).}%
\thanks{Code is available at \url{https://github.com/XuPeng23/AeroVLA}.}%
}

\maketitle

\begin{abstract}
Vision-language navigation for unmanned aerial vehicles requires visual interpretation and continuous control in three-dimensional environments. Existing hierarchical approaches often rely on dense oracle guidance or auxiliary object detectors, limiting navigation autonomy and potentially creating semantic gaps between multimodal perception and action. To address these limitations, we propose AeroVLA, a minimalist end-to-end vision-language-action framework. First, we introduce a dual-view perception strategy that reduces visual redundancy while preserving cues for forward navigation and precise grounding. Second, to improve navigation autonomy, we replace step-by-step oracle guidance with fuzzy hints that convey the approximate relative direction of the target. Finally, we unify continuous 3-degree-of-freedom kinematic commands and an intrinsic landing signal in a single control space, allowing the policy to decide when to stop without an external object detector. On TravelUAV, AeroVLA performs well in seen environments and shows strong generalization to unseen maps. We further examine the empirical basis of directional hint design, compare hint granularities and representations in closed loop, and probe policy attention and responses to textual edits. A Q8-quantized policy deployed on a Jetson Orin NX achieves an inference rate of 1.17 Hz, with real-world trials providing preliminary evidence of sim-to-real transfer without real-world fine-tuning.
\end{abstract}


\IEEEpeerreviewmaketitle

\section{Introduction}
\label{sec:intro}

\begin{figure*}[t]
  \centering
  \includegraphics[width=\linewidth]{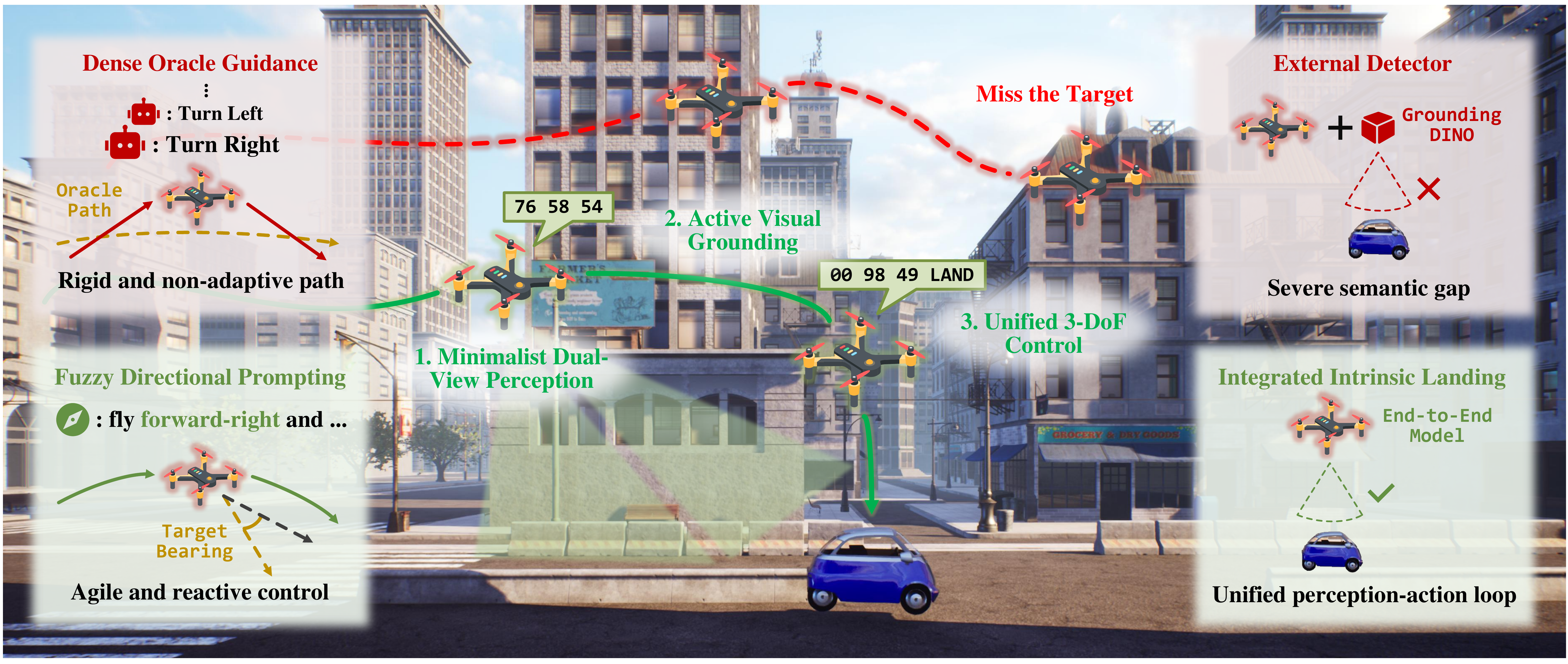}
  \caption{\textbf{Comparison of UAV navigation paradigms.} While existing modular methods (red) rely on oracle guidance and external detectors, AeroVLA (green) achieves agile autonomous navigation and precise landing via a unified end-to-end policy driven by fuzzy onboard hints and intrinsic stopping.}
  \label{fig:figure_teaser}
\end{figure*}

\IEEEPARstart{V}{ision-language} navigation (VLN) has made progress in ground-based robotics, and growing interest in autonomous aerial agents has brought the task into three-dimensional environments~\cite{sapkota2025uavs,tian2025uavs,javaid2024large}. In UAV-VLN, the agent must navigate to a target specified in natural language while operating in a six-degree-of-freedom (6-DoF) state space. As the vehicle changes position and orientation, the agent must interpret visual cues from evolving egocentric views and translate them into continuous motion commands. Recent benchmarks cover aspects of aerial autonomy, including object-goal navigation (e.g., UAV-ON~\cite{xiao2025uav}), spatial reasoning and mission planning (e.g., SpatialSky-Bench~\cite{zhang2025spatialsky} and UAVBench~\cite{ferrag2025uavbench}), and navigation in simulation (e.g., OpenFly~\cite{gao2026openfly} and TravelUAV~\cite{wang2025towards}). These capabilities are relevant to applications such as search and rescue and remote inspection.

Two common dependencies limit how much of the navigation task is handled by the policy itself. First, the original TravelUAV setting~\cite{wang2025towards} and several subsequent methods (e.g., LongFly~\cite{jiang2025longfly} and NavFoM~\cite{zhang2026embodied}) use dense guidance derived from ground-truth information, providing step-by-step cues that indicate how to proceed. While such guidance facilitates navigation, it reduces the extent to which the policy must determine the next action from visual observations and the target description. Second, some modular systems use an external object detector, such as Grounding DINO~\cite{liu2024grounding}, to trigger termination. In these systems, the navigation policy decides how to move, while a separate detector determines when to stop. As a result, a missed detection can prevent the system from stopping even after the UAV has reached the target vicinity.

As illustrated in Fig.~\ref{fig:figure_teaser}, we present \textbf{AeroVLA}, a minimalist end-to-end vision--language--action framework. Unlike modular approaches (red trajectory), in which dense oracle guidance can constrain flight paths and external detectors can create semantic gaps between navigation and stopping, AeroVLA (green trajectory) establishes a unified perception--action loop. By replacing step-by-step oracle guidance with fuzzy hints based on the current target bearing relative to the UAV, AeroVLA encourages active visual grounding to support agile and robust spatial reasoning. By mapping visual observations and language prompts directly to motion and stopping decisions, AeroVLA seamlessly unifies long-distance cruising and target-directed stopping within a single policy.

The original AeroVLA paper~\cite{xu2026aerovla} introduced the framework and evaluated its OpenVLA-7B implementation in simulation. This journal extension, titled AeroVLA+, investigates three questions: Can the same navigation framework be adapted to different vision--language architectures? What evidence supports the directional hint design, and how does the policy respond to changes in the hint or target description? Can a compact implementation run onboard and support closed-loop navigation in real-world flight without real-world fine-tuning?

In summary, our main contributions are three-fold:
\begin{itemize}
    \item \textbf{Minimalist End-to-End Navigation Framework:} We present an end-to-end UAV navigation framework combining dual-view perception, fuzzy directional hints, and a unified action space for motion and stopping. The framework maps visual observations and language instructions directly to navigation actions without step-by-step oracle guidance or external object detectors.
    \item \textbf{Directional Hint and Policy Response Analysis:} We investigate the relationship between target bearing and expert actions, evaluate hint granularity and representation in closed-loop navigation, and analyze policy responses through attention visualization and paired textual perturbations. These analyses reveal navigation trade-offs and varied responses to directional and target descriptions.
    \item \textbf{Onboard Deployment and Real-World Evaluation:} We deploy a Q8-quantized AeroVLA policy on an embedded UAV platform without real-world fine-tuning. We evaluate policy-driven navigation and stopping in real-world closed-loop trials, measure inference latency and energy consumption, and analyze sim-to-real limitations.
\end{itemize}

\section{Related Work}
\subsection{Benchmarks and Datasets for Aerial Agents}
Benchmarks and simulators provide a basis for evaluating aerial autonomy. AerialVLN~\cite{liu2023Aerialvln} and AVDN~\cite{fan2023aerial} pioneered instruction-following and dialog tasks, while UAV-ON~\cite{xiao2025uav} introduced open-world object navigation. More recent benchmarks have broadened the scope of evaluation: SpatialSky-Bench~\cite{zhang2025spatialsky} evaluates spatial reasoning, and UAVBench~\cite{ferrag2025uavbench} assesses mission planning. However, these benchmarks primarily evaluate high-level perception or abstract logic. OpenFly~\cite{gao2026openfly} provides diverse trajectories based on discrete macro-actions, whereas TravelUAV~\cite{wang2025towards} focuses on precise, continuous navigation in 3D. We adopt TravelUAV to rigorously evaluate our agent's continuous maneuvering capabilities.

\subsection{Vision-Language Navigation for UAVs}
UAV-VLN integrates multimodal perception, spatial reasoning, and motion planning in complex 3D environments~\cite{yao2025aeroverse}. Rather than grouping methods by their underlying algorithms, as in prior surveys, we organize them by control granularity to highlight the challenges of end-to-end execution.

\textbf{High-Level Planning and Waypoint Prediction.} Many approaches, including early baselines such as CMA~\cite{Anderson_2018_CVPR} and AVDN~\cite{fan2023aerial}, frame navigation as a planning problem and predict spatial waypoints for low-level controllers (e.g., PID). Modular systems such as CityNavAgent~\cite{zhang2025citynavagent}, SkyVLN~\cite{li2025skyvln}, and AeroDuo~\cite{wu2025aeroduo} generate long-horizon or collaborative plans, while frameworks such as UAV-VLA~\cite{sautenkov2025uav} focus on mission generation. Learning-based policies (TravelUAV~\cite{wang2025towards}, OpenVLN~\cite{lin2025openvln}, LongFly~\cite{jiang2025longfly}, NavFoM~\cite{zhang2026embodied}, FlightGPT~\cite{cai2025flightgpt}) regress waypoints, targets, or trajectories via fine-tuned foundation models and spatiotemporal contexts, while ANWM~\cite{zhang2025aerial} evaluates candidate trajectories using a generative world model. While effective for task decomposition, decoupling perception from control discards fine-grained visual cues critical for aerodynamic stability, introduces severe inference latency, and forces reliance on semantically unaware low-level controllers.

\textbf{Training-Free and Reasoning-Centric Approaches.} Another line of work uses frozen foundation models~\cite{team2023gemini, openai2023gpt4} without training a dedicated navigation policy. SPF~\cite{hu2025see}, for example, prompts a frozen model to predict 2D waypoints and then projects them into 3D using a heuristic, which often violates physical constraints because it does not account for scene depth. Meanwhile, TypeFly~\cite{chen2025typefly} generates code primitives for task planning. Despite their strong zero-shot capabilities, the sequential token generation of these massive LLMs creates inference latency fundamentally incompatible with real-time aerial agility.

\textbf{End-to-End Continuous Control.} This paradigm maps visual observations to continuous control signals (e.g., velocity, thrust). RaceVLA~\cite{serpiva2025racevla} and CognitiveDrone~\cite{lykov2025cognitivedrone} are early examples of fine-tuned VLA models adapted for flight. Nevertheless, these works are primarily confined to structured environments like racing tracks, simplifying navigation into discrete gate-selection tasks. CognitiveDrone incorporates an auxiliary VLM for lower-frequency reasoning separate from the high-frequency control loop. Lacking intrinsic and unified spatial reasoning, these models struggle with the semantic grounding required for unstructured open-world exploration.

To bridge the gap between decoupled hierarchical planning and continuous control in structured settings, AeroVLA introduces a minimalist VLA framework. By combining fuzzy directional prompting with intrinsic stopping in a single policy, AeroVLA supports robust spatial reasoning and precise maneuvering in open-world environments without relying on external detectors or lengthy reasoning chains.

\begin{figure*}[htbp]
  \centering
  \includegraphics[width=0.9\linewidth]{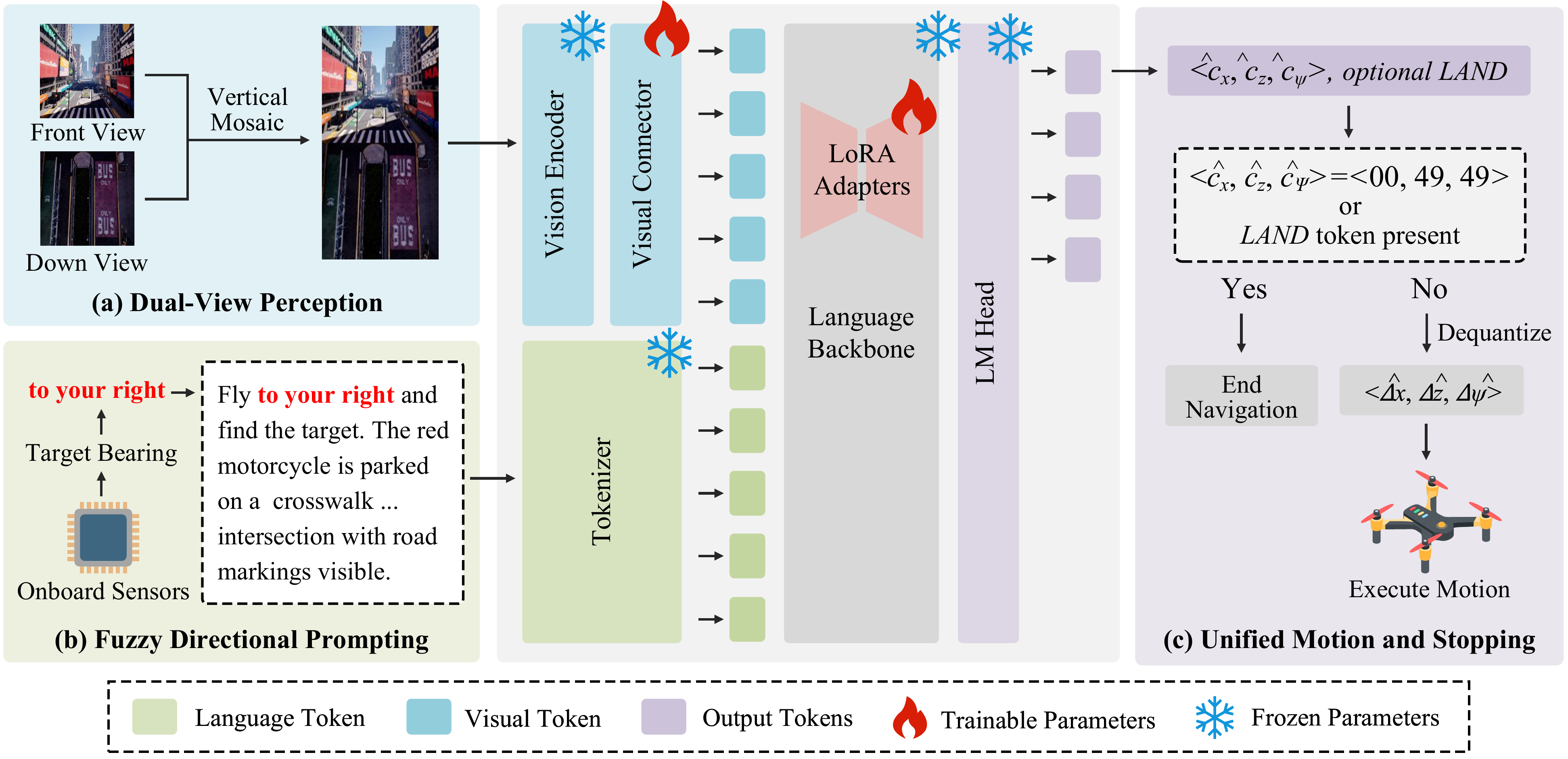}
  \caption{\textbf{Overview of the AeroVLA framework.} \textbf{(a) Dual-View Perception} stacks the front and downward views into a vertical mosaic. \textbf{(b) Fuzzy Directional Prompting} constructs a prompt by combining the target description with a fuzzy directional hint computed from the target position prior and the current UAV pose. \textbf{(c) Unified Motion and Stopping} ends navigation if the output contains a \texttt{LAND} token or the action codes equal $\langle 00, 49, 49\rangle$. Otherwise, the codes are dequantized into a 3-DoF motion command. In the LoRA fine-tuning configurations shown, only the main visual connector and the language-side LoRA adapters are trained.}
  \label{fig:figure_pipeline}
\end{figure*}

\subsection{Vision-Language-Action Models: From Ground to Air}
Vision-language-action (VLA) models bring perception and action generation together in a single policy, allowing robots to act directly on visual observations and language instructions. Generalist models like RT-2~\cite{zitkovich2023rt} and OpenVLA~\cite{kim2025openvla} demonstrate remarkable generalization by fine-tuning VLMs to output robot actions directly as language tokens. End-to-end learning has also been applied to ground navigation~\cite{shah2023vint, tian2024drivevlm, Ku2020room}, where a policy can act on its observations without first constructing an explicit map~\cite{cadena2017past}. These advances span manipulation and ground mobility, but neither setting directly addresses how to translate visual observations and language instructions into continuous motion commands during flight.

Extending the VLA paradigm to aerial platforms introduces fundamental challenges absent in ground-based settings. UAVs operate in a dynamic 6-DoF state space, where gravity and inertia shape vehicle motion and changes in roll and pitch are coupled with translation. Moreover, aerial maneuvers must respect flight constraints, since a collision can terminate the flight before the policy has a chance to recover. AeroVLA addresses these challenges by adapting direct action prediction to a 3-DoF navigation interface. Trained on expert demonstrations, the policy predicts forward and vertical displacements and heading changes and decides when to stop, while the flight controller handles low-level stabilization.

\section{Method}
\label{sec:method}
\subsection{Overview}
AeroVLA is a minimalist end-to-end vision--language--action framework for UAV navigation. As shown in Fig.~\ref{fig:figure_pipeline}, \textbf{(a) dual-view perception} combines forward and downward images into a vertical mosaic, while \textbf{(b) fuzzy directional prompting} augments the target description with a coarse bearing cue derived from the target position and the current UAV pose. A vision--language model takes the mosaic and prompt as inputs and predicts actions directly. With \textbf{(c) a unified action space for motion and stopping}, the same policy predicts 3-DoF motion commands and decides when to end navigation. The input construction and action interface are shared across model implementations.

\subsection{Minimalist Dual-View Perception}
\label{sec:perception}
Several UAV-VLN benchmarks provide multi-view observations, typically comprising five distinct camera views. Although these views broaden visual coverage, processing all of them at each decision step increases the computational load and can add inference latency on resource-constrained onboard hardware. AeroVLA instead adopts a dual-view design using front and downward RGB images. The front view provides cues for scene understanding and path selection, while the downward view offers a top-down perspective for target identification and ground alignment. This design is also well suited to consumer-grade UAVs equipped with forward- and downward-facing cameras.

As shown in Fig.~\ref{fig:figure_pipeline}(a), we stack the front image above the downward image to form a single visual input. Given $I_{\mathrm{front}}, I_{\mathrm{down}} \in \mathbb{R}^{H \times W \times 3}$, the resulting mosaic is
\[
I_{\mathrm{comp}}=[I_{\mathrm{front}}; I_{\mathrm{down}}] \in \mathbb{R}^{2H \times W \times 3},
\]
where the semicolon denotes concatenation along the height dimension. In the default AirSim~\cite{Shah2018AirSim} camera setup, the camera orientations and fields of view (FoVs) place neighboring regions of the scene on either side of the mosaic seam. When the mosaic seam coincides with a boundary in the encoder's patch grid, no patch straddles the two views, while self-attention can still relate patches across the seam. During fine-tuning, we freeze the visual encoder and train all parameters of the main visual connector. The connector maps the features extracted from the mosaic into the language model's embedding space, where the policy can use cues such as object appearance and terrain texture.

\subsection{Fuzzy Directional Prompting}
\label{sec:prompt}
Existing UAV-VLN methods such as TravelUAV~\cite{wang2025towards} often rely on dense, step-by-step oracle guidance derived from optimal trajectories, degrading the agent into a passive instruction follower. AeroVLA removes this dependency by providing fuzzy directional hints derived from the target position prior and the current UAV pose. Specifically, we define a mapping function $\mathcal{M}$ that discretizes the relative target bearing $\theta$ into coarse-grained semantic buckets, as detailed in Table~\ref{tab:fuzzy_hints}. Removing dense oracle guidance makes the learning task more demanding: replacing precise trajectory guidance with coarse directional priors deliberately introduces spatial ambiguity. This formulation accommodates imperfect real-world localization by reducing the need for precise bearing estimates. Without precise angular guidance, the policy must rely more on visual grounding to resolve the remaining ambiguity, which can help it cope with sensor noise and ambiguous observations.

\begin{table}[tbp]
\centering
\caption{Fuzzy directional hint mapping from onboard IMU/GNSS-derived relative angle.}
\label{tab:fuzzy_hints}
\footnotesize
\begin{tabular}{cc}
\toprule
Angle Range $|\theta|$ & Fuzzy Hint ($\theta > 0$ / $\theta < 0$) \\
\midrule
$0^\circ \le |\theta| \le 15^\circ$ & ``straight ahead'' \\
$15^\circ < |\theta| \le 60^\circ$ & ``forward-right'' / ``forward-left'' \\
$60^\circ < |\theta| \le 120^\circ$ & ``to your right'' / ``to your left'' \\
$120^\circ < |\theta| \le 180^\circ$ & ``to your right rear'' / ``to your left rear'' \\
\bottomrule
\end{tabular}
\end{table}

\begin{figure}[tbp]
  \centering
  \includegraphics[width=\linewidth]{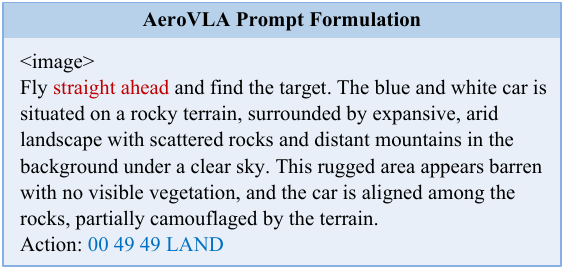}
  \caption{AeroVLA prompt formulation. The structured prompt comprises four components: (i) an \texttt{<image>} token for visual input, (ii) a fuzzy directional hint (red), (iii) a detailed target description, and (iv) the corresponding numerical control actions (blue).}
  \label{fig:figure_prompt}
\end{figure}

As illustrated in Fig.~\ref{fig:figure_prompt}, the input sequence begins with a visual placeholder, followed by the fuzzy directional hint and the detailed target description. This format brings the visual observation and language guidance together in a single input. AeroVLA follows a fully reactive policy, predicting each action from the current visual observation and prompt. By updating its actions as new observations arrive, the policy can respond to changes in the scene, supporting robust navigation in dynamic environments.

\textbf{Geometry-Consistent Supervision.} Dense oracle guidance can provide local context for a detour, whereas a fuzzy directional hint conveys only the coarse bearing to the target. As a result, the same pairing of a lateral target hint and a straight-flight label can have different meanings in expert demonstrations: it may reflect a delayed turn in open space or a valid detour when an obstacle blocks the lateral direction. To distinguish these cases, we use lateral depth maps $d_{\mathrm{lat}}$ to filter frames with a large absolute target bearing ($|\theta| > 60^\circ$) and a near-zero expert yaw rate ($\omega_\psi \approx 0$). If the lateral space is clear ($\min(d_{\mathrm{lat}}) > 20\,\mathrm{m}$), we discard the frame. If a nearby obstacle is detected ($\min(d_{\mathrm{lat}}) \leq 20\,\mathrm{m}$), we retain the frame because continuing straight may be appropriate. This filtering removes approximately 4\% of the training frames, reducing potentially inconsistent supervision while preserving examples of obstacle-related detours.

\subsection{Unified Action Space for Motion and Stopping}
\label{sec:action}
AeroVLA defines a continuous 3-DoF motion space $\mathcal{A}=\langle\Delta x,\Delta z,\Delta\psi\rangle$ for forward displacement, vertical displacement, and heading change. These high-level commands can be mapped to motion interfaces exposed by mainstream flight-control platforms, such as PX4, while low-level stabilization, including roll and pitch control, remains the responsibility of the flight controller. Rather than relying on detections from an external object detector such as Grounding DINO~\cite{liu2024grounding} to decide when to stop, AeroVLA learns motion and stopping within the same policy. During training, terminal frames are labeled with a zero-motion command $\langle 0,0,0\rangle$ and a \texttt{LAND} token. At inference, navigation ends if the output contains \texttt{LAND} or the action codes equal the exact zero-motion code $\langle 00,49,49\rangle$; otherwise, the codes are dequantized into a 3-DoF motion command. This formulation unifies motion and stopping under a single behavior cloning objective, allowing the policy to decide when to end navigation without an external detector.

\textbf{Numerical Action Encoding.} Earlier VLA methods such as RT-2~\cite{zitkovich2023rt} use dedicated tokens to represent discretized actions (e.g., \texttt{<act\_0>} through \texttt{<act\_255>}). AeroVLA instead represents action codes using numbers from the existing vocabulary of the language model, an approach previously explored in VLA-0~\cite{goyal2025vla}. With limited UAV demonstrations, reusing the existing vocabulary avoids the cold start of learning new action-token embeddings while allowing the model to draw on numerical relationships, such as magnitude and order, learned during pretraining. In AeroVLA, these numerical codes represent 3-DoF motion in the same output sequence that can also signal stopping.

We discretize each of the three motion dimensions into $N=99$ bins. At each time step $t$, the model autoregressively generates an output sequence $y_t$, from which we parse three numerical action codes:
\begin{equation}
    \langle \hat{c}_x, \hat{c}_z, \hat{c}_\psi \rangle = \operatorname{ParseCodes}(y_t),
    \qquad \hat{c}_k \in \{0,\ldots,98\}.
\end{equation}
The codes are deterministically dequantized into continuous commands $\langle \hat{\Delta x}, \hat{\Delta z}, \hat{\Delta \psi} \rangle$. Specifically, $\hat{\Delta x} \in [0, 5]$ m and $\hat{\Delta z} \in [-5, 5]$ m denote forward and vertical displacements, respectively, while $\hat{\Delta \psi} \in [-1.1, 1.1]$ rad (approximately $\pm63^\circ$) denotes the heading change. We limit the heading change per command as a conservative choice given the limited lateral visual coverage. Expert actions are clipped to the specified ranges before discretization.

\subsection{Training Objective}
We train AeroVLA by behavior cloning from expert demonstrations. Each training sample $(I_t,P_t,y_t^*)\in\mathcal{D}$ consists of the visual observation $I_t$, the structured prompt $P_t$, and the target output sequence $y_t^*$. The target sequence encodes the expert motion command and includes \texttt{LAND} on terminal frames. We minimize the autoregressive negative log-likelihood of the target output tokens:
\begin{equation}
    \mathcal{L} = -\mathbb{E}_{(I_t,P_t,y_t^*)\sim\mathcal{D}}
    \left[\sum_{j=1}^{|y_t^*|} \log p_\phi\!\left(y_{t,j}^*\mid I_t,P_t,y_{t,<j}^*\right)\right],
\label{eq:loss}
\end{equation}
where $y_{t,j}^*$ is the $j$-th token in the target sequence and $y_{t,<j}^*$ denotes the preceding target tokens. This frame-level supervision matches the reactive policy: each decision is conditioned on the current observation and prompt.

\section{Experiments}
\label{sec:experiments}

\subsection{Dataset and Evaluation Metrics}
\label{sec:dataset}

\textbf{Dataset.} We evaluate AeroVLA on the TravelUAV benchmark~\cite{wang2025towards}, specifically the \emph{UAV-Need-Help} task, which contains $\sim$12k human-piloted trajectories. In our evaluation, we replace the original step-by-step oracle guidance with coarse directional hints. We follow the official data splits. The training split contains 7,922 trajectories, and the Seen, Unseen Object, and Unseen Map test splits contain 1,418, 629, and 958 trajectories, respectively.

\textbf{Evaluation Metrics.} Following standard protocols~\cite{wang2025towards}, we report Navigation Error (NE) measuring the Euclidean distance to the target, Success Rate (SR) indicating the percentage of episodes ending within 20 meters of the target, Oracle Success Rate (OSR) indicating the percentage of episodes that come within 20 meters of the target at any point along their trajectories, and Success weighted by Path Length (SPL) to balance success with trajectory efficiency.

\subsection{Implementation Details}
\label{sec:implementation}

\textbf{Model Backbones.} We use OpenVLA-7B~\cite{kim2025openvla} for the main benchmark comparison and evaluate four additional backbones to assess the applicability of AeroVLA across model families: Qwen3-VL-2B, Qwen3.5-2B, Gemma4-E2B-it, and SmolVLM2-2.2B-Instruct. The OpenVLA implementation resizes the dual-view mosaic to $224\times224$ and processes it with two ViT-based~\cite{dosovitskiy2021an} visual encoders, SigLIP~\cite{Zhai_2023_ICCV} and DINOv2~\cite{oquab2024dinov}, before projecting the visual features into the Llama 2~\cite{touvron2023llama} embedding space. For the additional backbones, each view is resized to $384\times384$, yielding a $384\times768$ mosaic before model-specific visual preprocessing.

\textbf{Training Setup.} For each backbone, we freeze the visual encoder, fully fine-tune the main visual connector, and adapt the language backbone with LoRA~\cite{hu2022lora}. We train for five epochs with a global batch size of 64, using AdamW~\cite{loshchilov2019decoupled} and a cosine learning-rate schedule. For OpenVLA-7B, we use LoRA with rank 64, scaling factor 128, and dropout 0.05, yielding approximately 2.98\% trainable parameters. This implementation uses approximately 420k frames from 7,922 expert trajectories, with a weight decay of 0.03, gradient clipping at 1.0, and a peak learning rate of $2\times10^{-4}$ with 5\% warmup. Training takes approximately 35 hours on four RTX 4090 GPUs (24 GB each) in BF16 precision. The four additional backbones use a peak learning rate of $1\times10^{-4}$ with 300 warmup steps.

\textbf{Simulation Configuration.} We use AirSim~\cite{Shah2018AirSim} in \texttt{MaxDegreeOfFreedom} mode so that yaw can be commanded independently of the translational velocity. The predicted displacements are converted into velocity commands using a fixed cruise speed of $1.0$\,m/s, with the command duration determined by the predicted displacement. The commands are executed through the \texttt{moveByVelocityAsync} interface.

\begin{table*}[t]
\centering
\caption{Comparison on the Test Seen Set. SR, OSR, and SPL are reported in percentage (\%). Bold and underline denote the best and second-best model results.}
\label{tab:comparison_seen}
\footnotesize
\setlength{\tabcolsep}{5pt}
\begin{tabular}{lcccccccccccc}
\toprule
\multirow{2}{*}{Method} & \multicolumn{4}{c}{\textbf{Full}} & \multicolumn{4}{c}{\textbf{Easy}} & \multicolumn{4}{c}{\textbf{Hard}} \\
\cmidrule(lr){2-5} \cmidrule(lr){6-9} \cmidrule(lr){10-13}
 & NE$\downarrow$ & SR$\uparrow$ & OSR$\uparrow$ & SPL$\uparrow$ & NE$\downarrow$ & SR$\uparrow$ & OSR$\uparrow$ & SPL$\uparrow$ & NE$\downarrow$ & SR$\uparrow$ & OSR$\uparrow$ & SPL$\uparrow$ \\
\midrule
\rowcolor{gray!10}
Human & 14.15 & 94.51 & 94.51 & 77.84 & 11.68 & 95.44 & 95.44 & 76.19 & 17.16 & 93.37 & 93.37 & 79.85 \\
\midrule
Random Action     & 222.20 & 0.14  & 0.21  & 0.07  & 142.07 & 0.26  & 0.39  & 0.13  & 320.12 & 0.00  & 0.00  & 0.00  \\
Fixed Action      & 188.61 & 2.27  & 8.16  & 1.40  & 121.36 & 3.48  & 11.48 & 2.14  & 270.69 & 0.79  & 4.09  & 0.49  \\
CMA \cite{Anderson_2018_CVPR}           & 135.73 & 8.37  & 18.72 & 7.90  & 84.89  & 11.48 & 24.52 & 10.68 & 197.77 & 4.57  & 11.65 & 4.51  \\
TravelUAV-DA \cite{wang2025towards}    & 98.66  & 17.45 & 48.87 & 15.76 & 66.40  & 20.26 & 51.23 & 18.10 & 138.04 & 14.02 & 45.98 & 12.90 \\
NavFoM \cite{zhang2026embodied}       & 93.05  & 29.17 & 49.24 & 25.03 & 58.98  & 32.91 & 53.16 & 27.87 & 143.83 & 23.58 & 43.40 & 20.80 \\
LongFly \cite{jiang2025longfly} & \textbf{60.02} & \underline{36.39} & \textbf{65.87} & \underline{31.07} & \textbf{38.10} & \underline{38.52} & \textbf{71.90} & \underline{31.24} & \textbf{85.20} & \underline{33.94} & \textbf{58.94} & \underline{30.88} \\
\midrule
\rowcolor{lightpurple}
\textbf{Ours (AeroVLA 7B)} & \underline{65.88} & \textbf{47.96} & \underline{57.69} & \textbf{38.54} & \underline{43.76} & \textbf{49.30} & \underline{61.30} & \textbf{37.14} & \underline{93.16} & \textbf{46.30} & \underline{53.23} & \textbf{40.26} \\
\bottomrule
\end{tabular}
\end{table*}

\begin{table*}[t]
\centering
\caption{Zero-shot generalization on Out-of-Distribution (OOD) environments. UO and UM denote the Test Unseen Object and Test Unseen Map sets, respectively. SR, OSR, and SPL are reported in percentage (\%). Bold and underline denote the best and second-best results within each benchmark split.}
\label{tab:comparison_ood}
\footnotesize
\setlength{\tabcolsep}{5pt}
\begin{tabular}{clcccccccccccc}
\toprule
\multirow{2}{*}{\textbf{Split}} & \multirow{2}{*}{Method} & \multicolumn{4}{c}{\textbf{Full}} & \multicolumn{4}{c}{\textbf{Easy}} & \multicolumn{4}{c}{\textbf{Hard}} \\
\cmidrule(lr){3-6} \cmidrule(lr){7-10} \cmidrule(lr){11-14}
 & & NE$\downarrow$ & SR$\uparrow$ & OSR$\uparrow$ & SPL$\uparrow$ & NE$\downarrow$ & SR$\uparrow$ & OSR$\uparrow$ & SPL$\uparrow$ & NE$\downarrow$ & SR$\uparrow$ & OSR$\uparrow$ & SPL$\uparrow$ \\
\midrule
\multirow{7}{*}{\rotatebox[origin=c]{90}{\textbf{UO}}}
& Random Action     & 260.14 & 0.16  & 0.16  & 0.16  & 174.10 & 0.48  & 0.48  & 0.48  & 302.96 & 0.00  & 0.00  & 0.00  \\
& Fixed Action      & 212.84 & 3.66  & 9.54  & 2.16  & 151.66 & 6.70  & 13.88 & 3.72  & 243.29 & 2.14  & 7.38  & 1.38  \\
& CMA \cite{Anderson_2018_CVPR}           & 155.79 & 9.06  & 16.06 & 8.68  & 102.92 & 14.83 & 22.49 & 13.90 & 182.09 & 6.19  & 12.86 & 6.08  \\
& TravelUAV \cite{wang2025towards}    & 118.11 & 22.42 & 46.90 & 20.51 & 86.12  & 24.40 & 49.28 & 22.03 & 134.03 & 21.43 & 45.71 & 19.75 \\
& NavFoM \cite{zhang2026embodied}       & 108.04 & 29.83 & 47.99 & 27.20 & 70.51  & 32.54 & 50.72 & 29.54 & 133.01 & 28.03 & 46.18 & 25.64 \\
& LongFly \cite{jiang2025longfly} & \underline{66.74} & \underline{43.87} & \underline{64.56} & \underline{38.39} & \underline{54.84} & \underline{38.01} & \underline{56.84} & \underline{31.36} & \textbf{57.07} & \underline{50.25} & \textbf{74.16} & \underline{45.27} \\
\cmidrule(lr){2-14}
\rowcolor{lightpurple}
& \textbf{Ours (AeroVLA 7B)} & \textbf{61.45} & \textbf{56.60} & \textbf{64.86} & \textbf{46.61} & \textbf{45.72} & \textbf{56.94} & \textbf{64.11} & \textbf{43.76} & \underline{69.27} & \textbf{56.43} & \underline{65.24} & \textbf{48.03} \\
\midrule
\multirow{7}{*}{\rotatebox[origin=c]{90}{\textbf{UM}}}
& Random Action     & 202.98 & 0.00  & 0.00  & 0.00  & 158.46 & 0.00  & 0.00  & 0.00  & 265.88 & 0.00  & 0.00  & 0.00  \\
& Fixed Action      & 180.47 & 0.52  & 2.61  & 0.39  & 132.89 & 0.89  & 4.28  & 0.67  & 247.72 & 0.00  & 0.25  & 0.00  \\
& CMA \cite{Anderson_2018_CVPR}           & 141.68 & 2.30  & 10.02 & 2.16  & 102.29 & 3.57  & 14.26 & 3.33  & 197.35 & 0.50  & 4.03  & 0.50  \\
& TravelUAV \cite{wang2025towards}    & 138.80 & 4.18  & 20.77 & 3.84  & 102.94 & 4.63  & 22.82 & 4.24  & 189.46 & 3.53  & 17.88 & 3.28  \\
& NavFoM \cite{zhang2026embodied}       & 125.10 & 6.30  & 18.95 & 5.68  & 102.41 & 6.77  & 20.07 & 6.04  & 170.58 & 5.36  & 15.71 & 4.97 \\
& LongFly \cite{jiang2025longfly} & \underline{108.32} & \underline{11.27} & \underline{30.27} & \underline{9.32} & \underline{78.56} & \underline{12.96} & \underline{34.31} & \underline{10.32} & \underline{148.10} & \underline{9.02} & \underline{24.88} & \underline{7.98} \\
\cmidrule(lr){2-14}
\rowcolor{lightpurple}
& \textbf{Ours (AeroVLA 7B)} & \textbf{67.42} & \textbf{37.58} & \textbf{52.92} & \textbf{28.22} & \textbf{44.99} & \textbf{41.89} & \textbf{58.47} & \textbf{29.72} & \textbf{99.11} & \textbf{31.49} & \textbf{45.09} & \textbf{26.11} \\
\bottomrule
\end{tabular}
\end{table*}

\subsection{Baselines}
We compare the OpenVLA-7B implementation of AeroVLA with representative baselines on the official TravelUAV test splits. Baseline results are taken from prior work~\cite{wang2025towards, jiang2025longfly}.

\textbf{Heuristic Baselines.} Random Action and Fixed Action provide simple reference points for assessing task difficulty.

\textbf{Learned Navigation Baselines.} CMA~\cite{Anderson_2018_CVPR} is a recurrent neural network baseline for vision--language navigation. TravelUAV~\cite{wang2025towards} combines a language model for feature extraction with hierarchical decoders for trajectory regression and uses Grounding DINO~\cite{liu2024grounding} for target detection.

\textbf{Foundation and Temporal Models.} NavFoM~\cite{zhang2026embodied} is a navigation foundation model trained across multiple embodiments and uses a dedicated trajectory planning head. LongFly~\cite{jiang2025longfly} uses explicit spatiotemporal encoding to incorporate past observations into navigation decisions.

\subsection{Quantitative Results}
Tables~\ref{tab:comparison_seen} and~\ref{tab:comparison_ood} report the performance of AeroVLA with OpenVLA-7B and the baseline methods across the Seen, Unseen Object (UO), and Unseen Map (UM) splits of TravelUAV.

\textbf{Performance on Seen Environments.}
As shown in Table~\ref{tab:comparison_seen}, AeroVLA achieves the highest overall SR and SPL among the methods listed (\textbf{47.96\% SR} and \textbf{38.54\% SPL}), surpassing the strongest baseline (LongFly) by 11.57 and 7.47 percentage points, respectively. The performance gap becomes even more pronounced on the \textit{Hard} split involving long-horizon flights, where our SR advantage widens to 12.36 percentage points. While LongFly achieves a higher OSR by incorporating ground-truth directional hints, its OSR (65.87\%) is substantially higher than its SR (36.39\%). In contrast, AeroVLA achieves a higher SR despite a lower OSR. By unifying navigation and stopping within a single policy, AeroVLA learns when to end navigation without relying on external oracle triggers.

\textbf{Generalization to Unseen Objects.}
As summarized in Table~\ref{tab:comparison_ood} (Top, UO split), we evaluate robustness against novel target categories, where AeroVLA maintains clear superiority with \textbf{56.60\% SR} overall. While some baselines achieve higher OSR on the \textit{Hard} split with oracle guidance, reliance on explicit object detectors can make it harder to recognize and stop at out-of-distribution targets. In contrast, our method directly grounds novel visual concepts to control actions. These results suggest that our minimalist framework can draw on the open-vocabulary representations of the pretrained language model to identify targets beyond the categories seen during training.

\textbf{Adaptability to Unseen Maps.}
The Unseen Map split in Table~\ref{tab:comparison_ood} (Bottom, UM split) provides the strongest evidence of our generalization capability. In entirely novel environments, LongFly's SR drops to 11.27\%, suggesting that reliance on historical context and map-specific priors may limit transfer to unseen maps. In contrast, AeroVLA shows remarkable zero-shot adaptability, achieving \textbf{37.58\% SR} and \textbf{28.22\% SPL}. Both metrics are approximately three times those of LongFly. These results show that AeroVLA's reactive policy can transfer to unfamiliar environments by using current visual observations and directional prompts to guide its actions, without maintaining an explicit spatial memory.

\textbf{Computational Efficiency.} On the same RTX 4090, AeroVLA with OpenVLA-7B uses 17 GB of GPU memory and has a total inference latency of 0.38 s, compared with 20 GB and 0.63 s for TravelUAV. Although its backbone and prediction head take longer (0.35 s vs. 0.26 s), AeroVLA does not require the Assist and Grounding DINO modules, which together account for 0.37 s of TravelUAV's latency.

\begin{figure*}[t]
  \centering
  \includegraphics[width=0.82\linewidth]{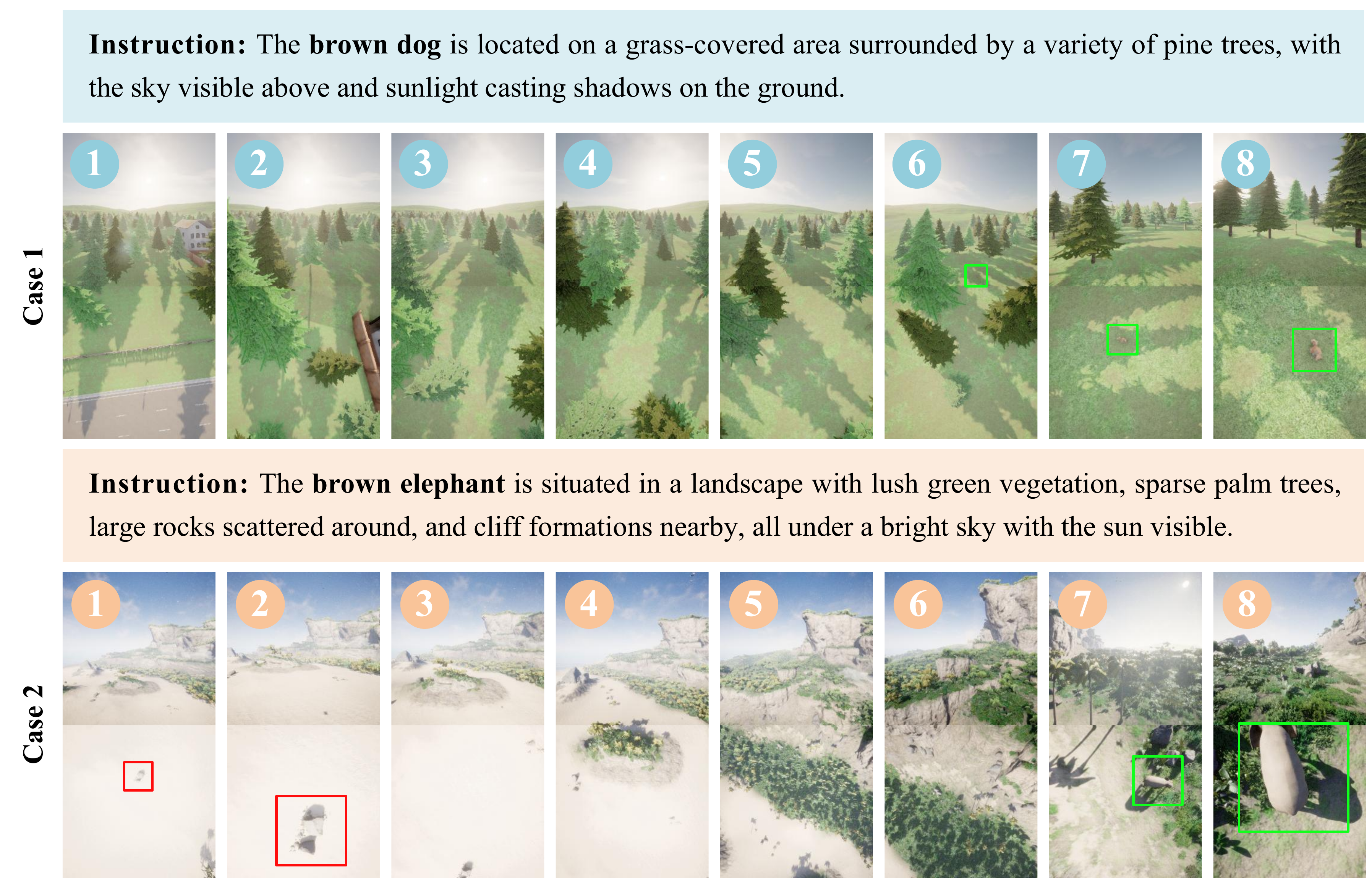}
  \caption{Qualitative visualization of our proposed AeroVLA. We display the vertical mosaic inputs (Front/Down) at key timesteps. The agent demonstrates \textit{precision maneuvering in clutter} (Top) and \textit{active error correction against distractors} (Bottom), validating the robustness of the end-to-end policy.}
  \label{fig:figure_qualitative}
\end{figure*}

\subsection{Qualitative Analysis}
Figure~\ref{fig:figure_qualitative} visualizes representative trajectories highlighting two distinct navigation behaviors, demonstrating robust decision-making capabilities of the agent.

\textbf{Precision Maneuvering in Clutter.} In unstructured settings like extensive forests (Figure~\ref{fig:figure_qualitative}, Top), AeroVLA leverages its decoupled 3-DoF action space for fine-grained control. The agent horizontally aligns with the target while maintaining altitude above vegetation, followed by a precise vertical descent to safely land.

\textbf{Active Error Correction against Distractors.} Under visual ambiguity (Figure~\ref{fig:figure_qualitative}, Bottom), the agent approaches a distractor object, briefly hovers for inspection, and upon recognizing the mismatch, autonomously climbs to resume the search. This active perception loop proves a capacity for self-correction that strictly exceeds simple trajectory regression.

\subsection{Ablation Study}
We conduct ablation experiments on the OpenVLA-7B implementation of AeroVLA to evaluate the effects of demonstration filtering, view selection, and numerical action encoding (Table~\ref{tab:ablation_data}).

\textbf{Robustness to Raw Demonstrations.} To assess whether AeroVLA's performance gains depend on data curation, we trained a variant on raw, uncleaned demonstrations. Without geometry-consistent filtering, the SR on unseen maps drops by 5.43 percentage points to 32.15\%, with noisy label conflicts likely contributing to the decline. These results show that data cleaning improves performance on unseen maps, while AeroVLA retains strong performance even when trained on raw demonstrations.

\textbf{Efficacy of Minimalist Perception.} A five-view variant incorporating redundant side and rear cameras severely degrades performance, plummeting the unseen map SR from 37.58\% to 21.71\%. This result supports the dual-view design in our setting, where broader visual coverage did not translate into better generalization to unseen maps.

\textbf{Advantage of Numerical Tokenization.} A variant utilizing custom action tokens instead of standard numerical digits experiences significant SR and SPL drops across all splits. These results support reusing the existing numerical vocabulary, which allows the model to draw on numerical magnitude and order learned during pretraining without having to learn new action-token embeddings from limited UAV demonstrations (Sec.~\ref{sec:action}).

\begin{table}[t]
\centering
\caption{Ablation on data curation, perception views, and action tokenization. Metrics are in percentage (\%).}
\label{tab:ablation_data}
\footnotesize
\setlength{\tabcolsep}{4pt}
\begin{tabular}{lcccccc}
\toprule
\multirow{2}{*}{Training Data / Method} & \multicolumn{2}{c}{\textbf{Seen}} & \multicolumn{2}{c}{\textbf{UO}} & \multicolumn{2}{c}{\textbf{UM}} \\
\cmidrule(lr){2-3} \cmidrule(lr){4-5} \cmidrule(lr){6-7}
 & SR$\uparrow$ & SPL$\uparrow$ & SR$\uparrow$ & SPL$\uparrow$ & SR$\uparrow$ & SPL$\uparrow$ \\
\midrule
LongFly~\cite{jiang2025longfly} & 36.39 & 31.07 & 43.87 & 38.39 & 11.27 & 9.32 \\
\midrule
Ours - custom tokens & 39.84 & 31.73 & 38.79 & 32.77 & 26.51 & 19.98 \\
Ours - 5-view input & 41.54 & 32.69 & 51.51 & 42.33 & 21.71 & 13.46 \\
Ours w/o filtering & 40.90 & 32.59 & 51.99 & 42.67 & 32.15 & 22.67 \\
\rowcolor{lightpurple}
\textbf{Ours (AeroVLA 7B)} & \textbf{47.96} & \textbf{38.54} & \textbf{56.60} & \textbf{46.61} & \textbf{37.58} & \textbf{28.22} \\
\bottomrule
\end{tabular}
\end{table}

\subsection{Applicability Across Different Models}
\label{sec:backbone_applicability}
To assess the applicability of AeroVLA beyond the original OpenVLA-7B implementation, we evaluate four additional vision--language backbones: Qwen3-VL-2B, Qwen3.5-2B, Gemma4-E2B-it, and SmolVLM2-2.2B-Instruct. All implementations use the same navigation framework. The closed-loop results on the Seen, Unseen Object, and Unseen Map splits (Table~\ref{tab:backbone_applicability}) demonstrate the versatility of AeroVLA in adapting diverse vision--language architectures to UAV navigation. We use Qwen3-VL-2B for the subsequent analyses of policy responses and for onboard deployment.

\begin{table}[htbp]
\centering
\caption{AeroVLA with different models. SR and SPL are reported as percentages.}
\label{tab:backbone_applicability}
\footnotesize
\setlength{\tabcolsep}{3pt}
\renewcommand{\arraystretch}{1.15}
\begin{tabular}{lcccccc}
\toprule
\multirow{2}{*}{Backbone} & \multicolumn{2}{c}{\textbf{Seen}} & \multicolumn{2}{c}{\textbf{UO}} & \multicolumn{2}{c}{\textbf{UM}} \\
\cmidrule(lr){2-3} \cmidrule(lr){4-5} \cmidrule(lr){6-7}
 & SR$\uparrow$ & SPL$\uparrow$ & SR$\uparrow$ & SPL$\uparrow$ & SR$\uparrow$ & SPL$\uparrow$ \\
\midrule
OpenVLA-7B & 47.96 & 38.54 & 56.60 & 46.61 & 37.58 & 28.22 \\
\midrule
\rowcolor{lightpurple}
Qwen3-VL-2B & 51.91 & 41.75 & 60.41 & 51.21 & 42.69 & 35.37 \\
Qwen3.5-2B & 54.58 & 44.76 & 61.36 & 52.42 & 42.48 & 36.26 \\
Gemma4-E2B & 47.18 & 37.22 & 49.28 & 40.28 & 44.57 & 35.91 \\
SmolVLM2-2.2B & 41.68 & 33.02 & 44.99 & 37.33 & 40.40 & 29.98 \\
\bottomrule
\end{tabular}
\end{table}

\section{Analysis of Directional Hints and Policy Responses}
\label{sec:hint_input_analysis}

\subsection{Statistical Relationship Between Target Bearing and Expert Actions}
\label{sec:bearing_action_statistics}
We analyze 402,839 nonterminal frames from 7,611 trajectories across 11 maps in the seven-bucket training dataset. Continuous body-frame target bearing is recovered geometrically from the target position and current pose, independently of hint categories. Expert yaw is measured before clipping and discretization, characterizing raw demonstrations rather than bounded action supervision. The final frame of each trajectory is excluded.

\begin{figure}[htbp]
    \centering
    \includegraphics[width=0.77\linewidth]{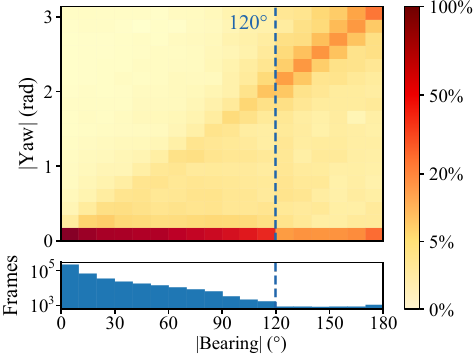}
    \caption{Distribution of absolute expert yaw conditioned on absolute target bearing. The dashed line marks the $120^\circ$ boundary between lateral and rearward hints. The lower panel shows frame counts on a logarithmic scale.}
    \label{fig:bearing_yaw_conditional}
\end{figure}

Figure~\ref{fig:bearing_yaw_conditional} shows the distribution of absolute expert yaw conditioned on absolute target bearing, with each bearing column normalized separately. Small-yaw actions coexist with larger turns across lateral target bearings but become less prevalent beyond approximately $120^\circ$. This pattern supports the distinction between lateral and rearward hints at $120^\circ$. The varied yaw responses within each bearing bin also indicate that target bearing does not uniquely determine the immediate action.

\subsection{Ablations on Hint Granularity and Representation}
\label{sec:hint_ablation}
We compare 5-bucket hints (absolute-bearing boundaries $36^\circ$, $108^\circ$), the default 7-bucket hints ($15^\circ$, $60^\circ$, $120^\circ$), 12-clock hints ($30^\circ$ sectors; 12 o'clock ahead, 3 o'clock right), and numerical target bearings in degrees. As shown in Table~\ref{tab:hint_granularity}, seven buckets perform best on Seen and UO, while numerical bearings lead on UM. Twelve-clock hints outperform five buckets but remain below seven buckets. These results suggest that finer directional information does not necessarily improve navigation. This is consistent with target bearing providing guidance rather than uniquely specifying the appropriate action.

\subsection{Attention and Textual Perturbation Analysis}
\label{sec:attention_perturbation}
\begin{figure*}[t]
    \centering
    \includegraphics[width=0.9\linewidth]{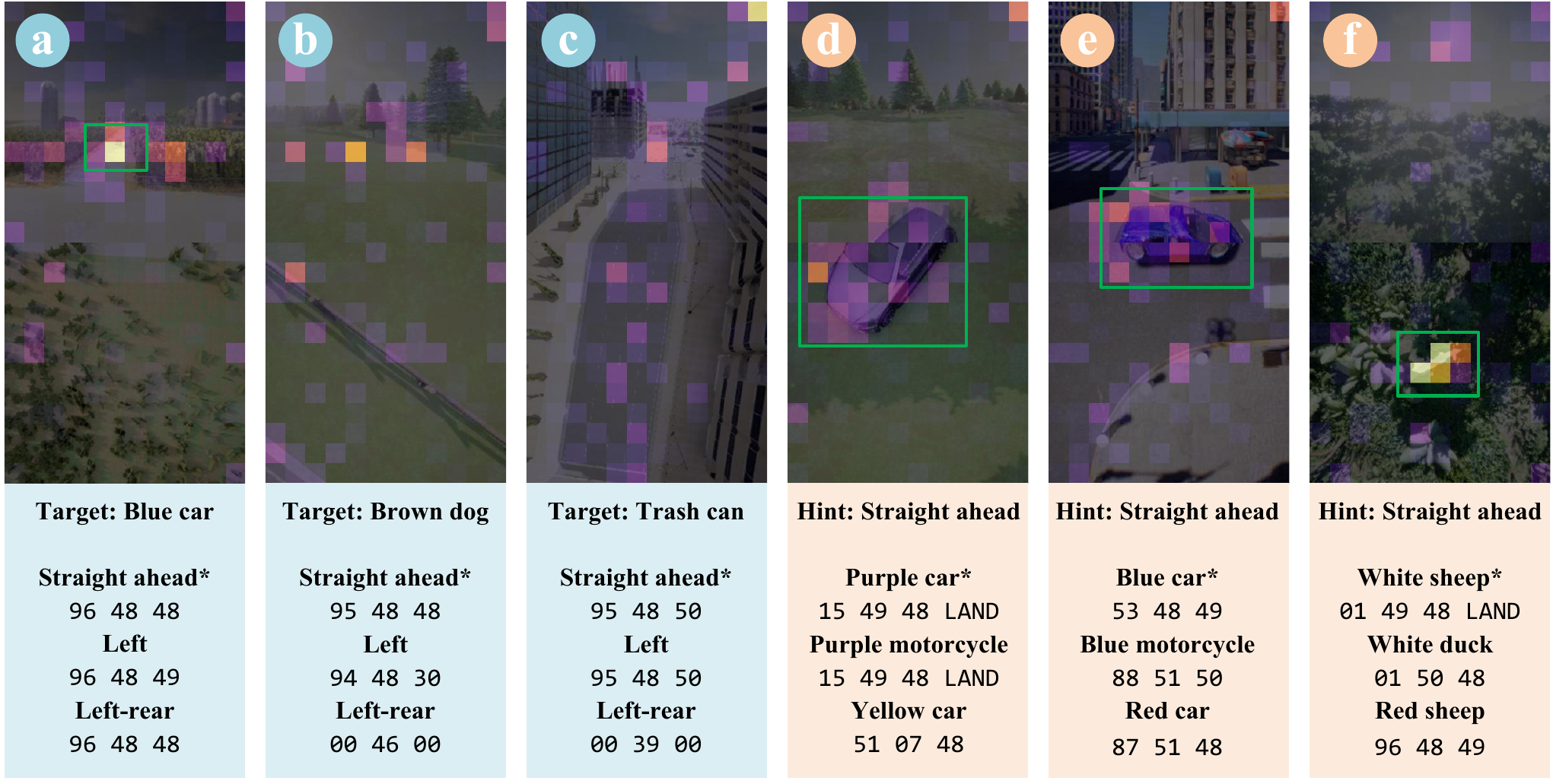}
    \caption{Original-input attention maps (front above, down below; shared scale) and outputs under directional or target-description edits. Triplets encode forward, vertical, and yaw actions; LAND denotes stopping. Asterisks mark original inputs; green boxes show original targets for reference only.}
    \label{fig:attention_text_cases}
\end{figure*}

\textbf{Attention Visualization.} Figure~\ref{fig:attention_text_cases} presents six illustrative cases using the Qwen3-VL-2B policy. Attention maps are computed from the original inputs by averaging numerical-action query attention across heads, action fields, and all 28 layers, then normalizing jointly over the front and downward views. Figure~\ref{fig:attention_text_cases}(a)--(c) illustrates scene-dependent responses to directional edits. The policy maintains forward motion in (a), where the target is visible along the forward corridor, whereas rearward hints induce stronger reorientation in (b) and (c). In (d)--(f), category and color substitutions alter stopping decisions and motion commands to varying degrees. Some edits preserve the original response, whereas others remove the LAND token from the output or induce substantial forward motion.

\begin{table}[tbp]
\centering
\caption{Ablation on directional hint granularity and representation. Metrics are percentages.}
\label{tab:hint_granularity}
\footnotesize
\setlength{\tabcolsep}{4pt}
\begin{tabular}{lcccccc}
\toprule
\multirow{2}{*}{Directional Hint} & \multicolumn{2}{c}{\textbf{Seen}} & \multicolumn{2}{c}{\textbf{UO}} & \multicolumn{2}{c}{\textbf{UM}} \\
\cmidrule(lr){2-3} \cmidrule(lr){4-5} \cmidrule(lr){6-7}
 & SR$\uparrow$ & SPL$\uparrow$ & SR$\uparrow$ & SPL$\uparrow$ & SR$\uparrow$ & SPL$\uparrow$ \\
\midrule
5-bucket & 42.31 & 33.79 & 53.73 & 44.08 & 36.12 & 30.29 \\
\rowcolor{lightpurple}
7-bucket (Ours) & 51.91 & 41.75 & 60.41 & 51.21 & 42.69 & 35.37 \\
12-clock & 46.33 & 37.67 & 56.75 & 48.39 & 39.46 & 33.46 \\
Numerical bearing & 48.31 & 40.04 & 54.21 & 46.48 & 44.36 & 37.61 \\
\bottomrule
\end{tabular}
\end{table}

\textbf{Directional Perturbation.} We evaluate 600 samples, with 50 from each of 12 maps, using nonterminal frames with an original straight-ahead hint. We fix the image and target description and replace the hint with Left, Right, Left rear, or Right rear. Table~\ref{tab:direction_text_response} groups predicted yaw commands into straight ($|\Delta\psi|<0.2$ rad), small turns ($0.2\leq|\Delta\psi|<0.7$ rad), and large turns ($|\Delta\psi|\geq0.7$ rad), with L/R denoting left/right. Directional hints shift steering toward the indicated side: lateral hints retain near-straight motion in most samples, whereas rearward hints elicit large turns toward the indicated side in over half of the samples (51.5\% for Left rear and 53.5\% for Right rear). These results show that hint direction affects both the direction and magnitude of predicted turns.

\textbf{Target Perturbation.} Language descriptions can help distinguish targets from distractors in aerial imagery~\cite{xue2025avltrack}. We test whether target descriptions also affect stopping decisions on 480 samples, with 40 from each of 12 maps. For each sample, we keep the image and directional hint fixed and perturb the target description through a color or category substitution. Table~\ref{tab:target_land_response} shows that the active-stop rate decreases from 55.0\% to 36.9\%. The larger-object category group (cars, trucks, ambulances, tents, and tables) exhibits a decrease of 25.9 percentage points, compared with 11.3 percentage points for other targets. These results indicate that target descriptions influence stopping decisions, with different response magnitudes across target groups.

\begin{table}[tbp]
    \centering
    \caption{Steering distributions under directional hints.}
    \label{tab:direction_text_response}
    \footnotesize
    \setlength{\tabcolsep}{3pt}
    \renewcommand{\arraystretch}{1.15}
    \begin{tabular}{lccccc}
    \toprule
    Hint & L-large & L-small & Straight & R-small & R-large \\
    \midrule
    Original   & 0.0\%  & 1.0\%  & 97.7\% & 1.0\%  & 0.3\% \\
    Left       & 22.7\% & 12.3\% & 64.5\% & 0.5\%  & 0.0\% \\
    Right      & 0.3\%  & 0.2\%  & 68.8\% & 12.8\% & 17.8\% \\
    Left rear  & 51.5\% & 2.7\%  & 41.0\% & 0.5\%  & 4.3\% \\
    Right rear & 3.8\%  & 0.0\%  & 38.2\% & 4.5\%  & 53.5\% \\
    \bottomrule
    \end{tabular}
\end{table}

\section{Real-World Deployment and Evaluation}
\label{sec:realworld_deployment}
\subsection{Platform and Onboard Pipeline}
\begin{figure}[htbp]
    \centering
    \includegraphics[width=0.65\linewidth]{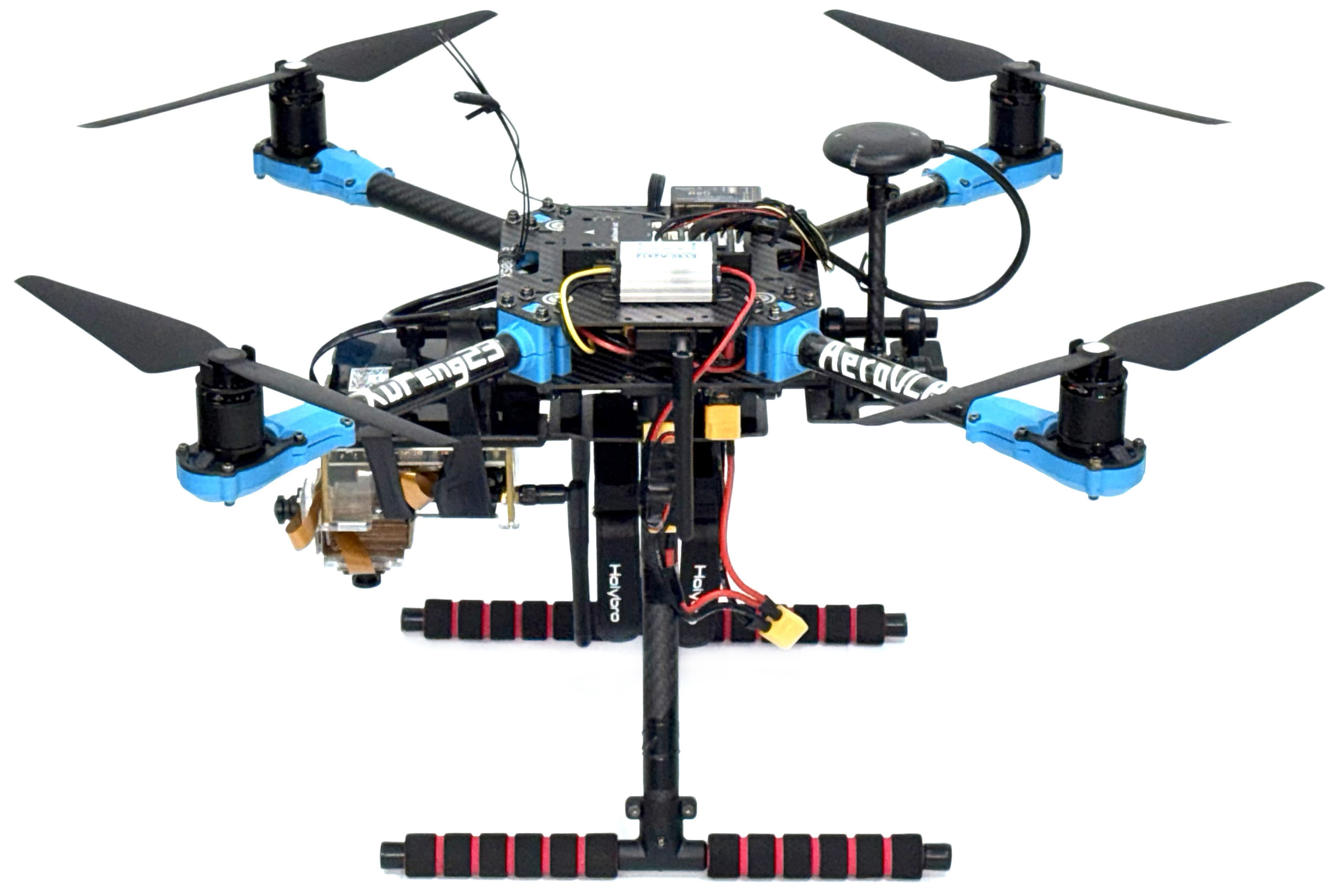}
    \caption{Quadrotor platform for onboard deployment and real-world evaluation.}
    \label{fig:realworld_platform}
\end{figure}

The platform combines a Holybro X500 V2 quadrotor, a Pixhawk 6C flight controller, and an NVIDIA Jetson Orin NX 16GB onboard computer (Fig.~\ref{fig:realworld_platform}). Images from the forward-facing and downward-facing IMX219 cameras are undistorted and cropped to match the simulated field of view. A Q8-quantized AeroVLA policy based on Qwen3-VL-2B runs onboard via llama.cpp without real-world fine-tuning.

\subsection{Evaluation Protocol and Safety}
\textbf{Task settings.} We evaluate the policy in two environments: (i) an open, unobstructed grass field to assess basic navigation, instruction following, and target recognition; and (ii) a plaza where trees, buildings, and terrain elevation changes introduce occlusions along the route, to assess navigation under geometric and visibility constraints. Targets are placed approximately 50\,m from the starting position, with varied initial UAV headings. We use electric bicycles and traffic cones as targets.

\textbf{Execution procedure.} Before each trial, the target coordinates are recorded once using the UAV's onboard GNSS receiver and remain fixed throughout the trial. We provide a short textual description of the target, manually take off to approximately 3\,m, and switch to OFFBOARD mode to begin navigation. As in simulation, inference and action execution alternate, with each action completed before the next inference step. Actions are executed with operator confirmation, and the operator can terminate the trial and take over by switching to POSCTL mode if a safety risk arises.

\textbf{Evaluation criteria.} A trial ends when the model initiates a stop, the operator takes over, or a technical abort occurs, whichever happens first. Any subsequent flight is excluded from evaluation. In field trials, a model-initiated stop ends navigation and commands the UAV to hover. Success requires a model-initiated stop within 5\,m horizontal distance of the target. Oracle success requires entering this target region before or at trial termination, regardless of whether the policy stops successfully. SR and OSR are computed over all formal trials, including technical aborts.

\begin{table}[tbp]
    \centering
    \caption{Stop responses to target-description perturbations.}
    \label{tab:target_land_response}
    \footnotesize
    \setlength{\tabcolsep}{5pt}
    \renewcommand{\arraystretch}{1.15}
    \begin{tabular}{lcccc}
    \toprule
    Targets & $N$ & Original & Perturbed & Change (pp) \\
    \midrule
    All & 480 & 55.0\% & 36.9\% & $-18.1$ \\
    Larger objects & 224 & 60.3\% & 34.4\% & $-25.9$ \\
    Others & 256 & 50.4\% & 39.1\% & $-11.3$ \\
    \bottomrule
    \end{tabular}
\end{table}

\subsection{Measured Results}
\textbf{Navigation outcomes.} Across 16 evaluated trials in the two environments, the policy achieves \textbf{56.3\% SR (9/16)} and \textbf{68.8\% OSR (11/16)}. Nine trials end with model-initiated stopping within the target region, while two additional trials reach the region but terminate with operator intervention. The remaining five trials comprise two collision-risk interventions, one GNSS-related navigation failure, and two control or software-related aborts. Successful trials show the UAV adjusting its heading, approaching the specified target, and stopping within the target region. These results provide preliminary evidence of sim-to-real task transfer without real-world fine-tuning.

\textbf{Onboard efficiency.} In an offline benchmark with 54 post-warm-up requests at $384\times768$, the policy achieves a mean latency of 854.4\,ms and an inference rate of \textbf{1.17\,Hz}. Request timing includes input serialization, model inference through the local service, communication, and response decoding. Separately sampled camera-pipeline measurements average 36.3\,ms, including acquisition, image processing, and preview JPEG encoding. With Q8\_0 language weights and an F16 vision encoder/projector, the system operates in the 40\,W power mode, with an average module input power of 23.52\,W and an estimated energy consumption of 20.10\,J per request. Module-level measurements include camera preview and background system activity.

\subsection{Sim-to-Real Analysis}
\begin{figure}[htbp]
    \centering
    \includegraphics[width=\linewidth]{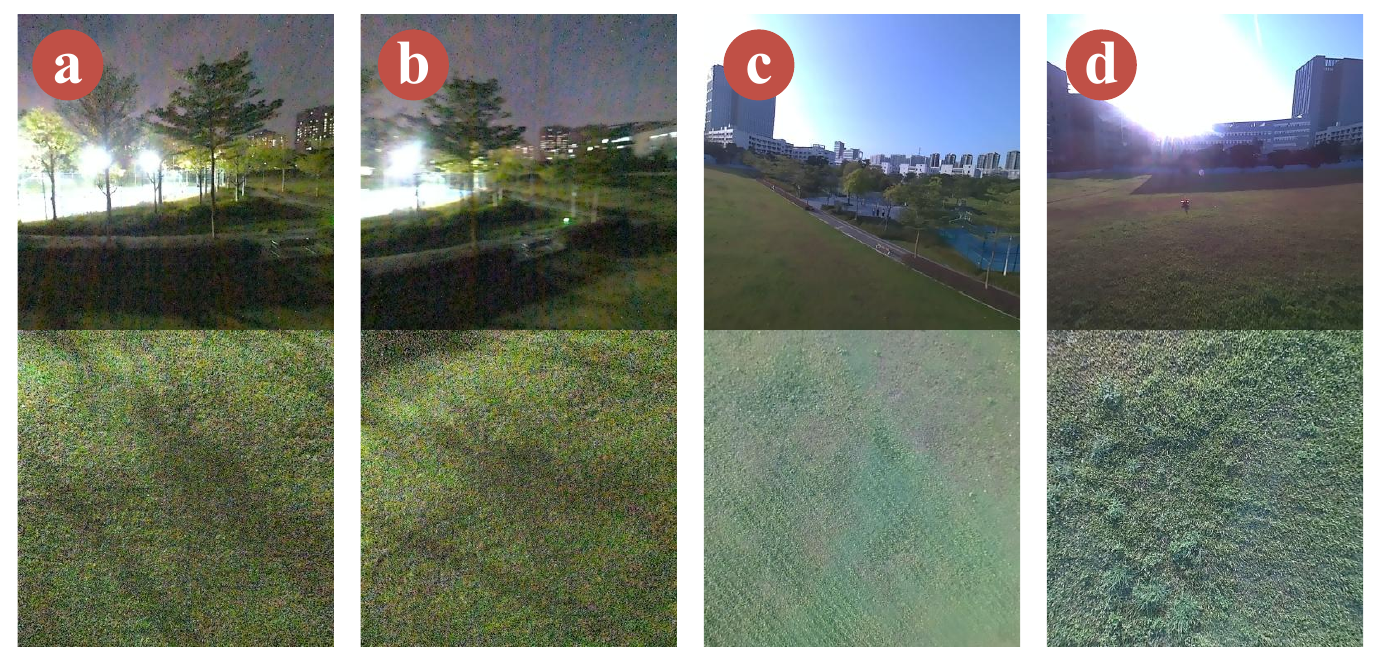}
    \caption{Real-world visual observations (front above, down below): (a) low-light noise, (b) motion blur, (c) camera-view tilt, and (d) backlighting.}
    \label{fig:sim_to_real}
\end{figure}

\textbf{Visual differences.} To examine policy responses to sim-to-real visual differences, we conduct offline inference on four real-world observations with low-light noise, motion blur, camera-view tilt, and strong backlighting (Fig.~\ref{fig:sim_to_real}). Despite these visual degradations, the predicted actions are consistent with both the scene and the textual cues: the policy turns right in response to the directional hints in (a)--(c), predicts a climb in (b) consistent with clearing the trees ahead, and commands predominantly forward motion toward the traffic cone in (d). These examples suggest that the policy can still use visual and textual cues jointly to select appropriate actions without real-world fine-tuning.

\textbf{Localization uncertainty.} Unlike the exact localization used in simulation, real-world GNSS measurements are subject to error. Directional hints provide coarse guidance, while visual grounding supports target approach and stopping once the target is visible. However, inaccurate localization can still misdirect navigation, as observed in one trial.

\section{Limitations}
\label{sec:limitations}
The current policy relies on the latest visual observation and directional hint without explicit temporal memory, limiting its ability to maintain spatial context for long-horizon exploration and backtracking. Distinguishing visually similar objects using fine-grained target descriptions remains challenging. With behavior cloning, reliability may also decline in out-of-distribution scenarios that are poorly represented in the expert demonstrations.

\section{Conclusion}
This paper presents AeroVLA, fundamentally rethinking the prevailing modular methodologies in UAV vision-language navigation. Our work introduces a novel perspective to the field by establishing a minimalist end-to-end Vision-Language-Action paradigm. By combining visual observations with target descriptions and fuzzy directional hints, and unifying navigation and intrinsic stopping in a single policy, we eliminate reliance on dense oracle guidance and external object detectors. Simulation results show that AeroVLA generalizes to unseen targets and maps without explicit spatial memory or complex auxiliary modules. The extended analyses provide empirical support for the directional hint design, evaluate hint granularity and representation through closed-loop ablations, and examine policy attention and action responses under directional and target-description perturbations. Onboard deployment and preliminary flight trials show how a compact VLA model, Qwen3-VL-2B, can turn visual observations and language instructions into onboard decisions for closed-loop UAV navigation without real-world fine-tuning. We anticipate that this minimalist end-to-end approach will provide a foundation for future aerial agents operating in open-world environments.

\bibliographystyle{IEEEtran}
\bibliography{ref}

\end{document}